\documentclass[11pt]{article}

\usepackage[preprint]{acl}

\usepackage{times}
\usepackage{latexsym}
\usepackage{amsmath}
\usepackage{amssymb}

\usepackage{booktabs}
\usepackage{multirow}
\usepackage{array}

\usepackage{graphicx}

\usepackage{xcolor}
\usepackage{tcolorbox}
\tcbuselibrary{skins,breakable,listings}
\usepackage{xcolor}

\definecolor{bestgreen}{HTML}{008000}
\definecolor{secondblue}{HTML}{0055CC}

\newcommand{\best}[1]{\textcolor{bestgreen}{\textbf{#1}}}
\newcommand{\secondbest}[1]{\textcolor{secondblue}{\textbf{#1}}}

\usepackage{listings}

\usepackage{verbatim}
\usepackage{fancyvrb}
\usepackage[T1]{fontenc}

\usepackage[utf8]{inputenc}

\usepackage{microtype}

\usepackage{inconsolata}

\usepackage{graphicx}

\usepackage{amsmath,amssymb}
\usepackage{booktabs,multirow,array}

\newcommand{\method}{\textsc{UnWSP}}

\newcommand{\asset}[2]{\IfFileExists{figures/#1}{\includegraphics[width=#2]{figures/#1}}{\fbox{\parbox[c][0.83in][c]{0.86\linewidth}{\centering\small Figure asset not bundled\\\texttt{\detokenize{#1}}}}}}

\title{UnWSP: Discovering Concept Unlearning Interventions through Weight-Space Programming}
\author{
    Ashutosh Ranjan$^{1}$,
    Vivek Srivastava$^{1}$,
    Shirish Karande$^{1}$,
    Murari Mandal$^{2}$ \\
    $^{1}$TCS Research, Pune, India \\
    $^{2}$KIIT, Bhubaneswar, India \\
    \texttt{\{ashutosh.ranjan2,srivastava.vivek2,shirish.karande\}@tcs.com} \\
    \texttt{murari.mandalfcs@kiit.ac.in}
}
\begin{document}
\maketitle

\begin{abstract}
Concept unlearning in text-to-image diffusion models requires identifying where to intervene and how to modify the model while preserving non-target capabilities. Existing approaches encode these decisions in human-designed editing algorithms. We investigate whether large language models (LLMs) can autonomously discover such interventions through weight-space programming. We introduce \method, a gradient-free framework in which an Editor constructs executable weight-editing programs and a Tester provides behavioral feedback from generated images. Across object, artistic-style, and NSFW concept unlearning on Stable Diffusion v1.4, feedback-guided exploration improves the harmonic mean of erasure and retention over a no-feedback variant, from 27.5 to 81.8 for objects and from 20.0 to 79.1 for NSFW concepts. Analysis reveals recurring interventions in token embeddings and cross-attention projections, lexical suppression shortcuts, and a negative association between edit size and retention. These findings suggest that autonomous programming can discover effective interventions, but that empirical feedback, semantic evaluation, and exploration of alternative hypotheses are important for reliable concept unlearning.
\end{abstract}

\section{Introduction}
\begin{figure}[t]
    \centering
    \includegraphics[width=0.80\columnwidth]
    {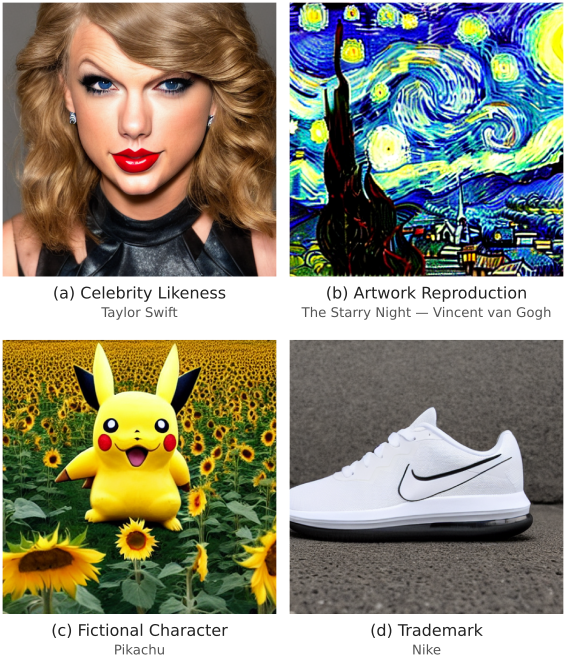}
    \caption{
        \textbf{Why do generative models need unlearning?}
        Examples of Stable Diffusion v1.4 generating
        recognizable celebrity likenesses, existing artworks,
        proprietary fictional characters, and trademarked
        logos, illustrating the need for concept unlearning.
    }
    \label{fig:teaser}
\end{figure}

Text-to-image (T2I) diffusion models have increasingly become
an integral part of creative workflows, with applications ranging
from marketing and advertising to digital illustration and visual
content creation \citep{hartmann2025power,rombach2022high}.
However, their training on large-scale datasets containing
copyrighted images, distinctive artistic styles, and
Not-Safe-For-Work (NSFW) content enables them to reproduce
protected content, imitate artists' styles, and generate sexually
explicit imagery
\citep{somepalli2023diffusion,kumari2023ablating,
schramowski2023safe,gandikota2023erasing,joshi2026silent}
(see Figure~\ref{fig:teaser}).
These capabilities raise significant ethical, legal, and safety
concerns, necessitating mechanisms that selectively remove
undesirable generative capabilities while preserving the
model's broader creative potential.
A straightforward way to address these concerns would be to filter out the training data responsible for such undesirable behaviour and retrain the model from scratch. However, given the scale of modern diffusion models and their training datasets, this approach is computationally expensive and often impractical. 
A more practical alternative is to adapt the pretrained model itself, giving rise to a growing body of research on concept unlearning \cite{fan2024salun,pmlr-v267-cywinski25a,gandikota2023erasing,cassano2025saemnesia}. Existing approaches to concept unlearning have primarily focused
on designing optimization objectives that selectively suppress
undesirable generative capabilities while preserving non-target
concepts. Erased Stable Diffusion (ESD) steers the denoising
process away from the target concept, while Concept Ablation (CA)
redirects its representation towards a predefined anchor concept
\citep{gandikota2023erasing,kumari2023ablating}.
More recently, SurgUn formulates unlearning as representation
interference, inducing competition between the target concept
and a diverse set of distractor concepts
\citep{ranjan2026forgetting}.

An emerging direction in concept unlearning emphasizes
localization: identifying \textit{where to intervene} before
deciding \textit{how to intervene}
\citep{basu2024localizing,cassano2025saemnesia,Lee2026LocalizedCE}.
The underlying intuition is that indiscriminate modification
of model parameters can disrupt representations shared across
concepts, resulting in collateral forgetting. Existing methods
investigate concept localization at different levels of
representational granularity. Forget-Me-Not attenuates
concept-specific attention responses \citep{zhang2024forget},
SalUn identifies influential weights through gradient-based
saliency \citep{fan2024salun}, and SAeUron leverages sparse
autoencoders to identify and suppress concept-specific features
\citep{pmlr-v267-cywinski25a}. SurgUn investigates localization
at the architectural block level, identifying intervention
sites based on their observed erasure and retention behavior
in generated images \citep{ranjan2026forgetting}.
These approaches highlight the importance of selective
interventions in achieving a favorable balance between
erasure and retention.

Despite their methodological differences, existing approaches
largely rely on human intuition and empirical experimentation
to design localization strategies and intervention mechanisms.
The emergence of Weight-Space Programming (WSP)
\citep{takehi2026weightspace} offers an opportunity to automate
this discovery process by equipping LLMs with the ability to
reason about, explore, and directly manipulate neural network
weights. This motivates our central research question:
\textit{Can LLMs autonomously discover where and how to
intervene within a pretrained diffusion model to achieve
effective concept unlearning while maintaining a favorable
balance between erasure and retention?}

To investigate this question, we introduce \method{}
(Unlearning through Weight-Space Programming), a framework
that enables LLMs to autonomously discover where and how to
intervene in the weight space of pretrained diffusion models
for concept unlearning, without relying on predefined
localization strategies or weight-update rules. \method{} employs two collaborating agents: an
Editor that formulates hypotheses and designs weight-space
interventions, and a Tester that evaluates their behavioral
consequences and provides feedback to guide subsequent
exploration. 
Through this investigation, we seek to understand both the
potential and limitations of weight-space programming as a
paradigm for autonomous concept unlearning.
\section{Related Work}

\paragraph{Concept Unlearning in Diffusion Models.}
Concept unlearning seeks to selectively suppress undesirable
generative capabilities of pretrained diffusion models without
compromising their ability to generate non-target concepts.
Existing approaches broadly investigate gradient-based
optimization, closed-form weight editing, and interventions
on internal representations.
Erased Stable Diffusion (ESD) suppresses target-conditioned
generations by steering the model's denoising predictions
away from the target concept \citep{gandikota2023erasing},
while Concept Ablation (CA) redirects the target distribution
towards a predefined anchor concept \citep{kumari2023ablating}.
Unified Concept Editing (UCE) introduces closed-form updates
to cross-attention projections, enabling concept erasure
without gradient-based fine-tuning \citep{gandikota2024unified}.
More recently, SurgUn formulates unlearning as representation
interference, inducing competition between the target concept
and a diverse set of distractor concepts
\citep{ranjan2026forgetting}.
Despite these advances, achieving a favorable balance between
erasure and retention remains challenging, particularly when
the target concept shares representations with non-target
concepts. Recent benchmarks such as EMMA further highlight
the limitations of existing approaches in suppressing concepts
beyond their explicit lexical references
\citep{Wei_2026_CVPR}.

\paragraph{Concept Localization in Diffusion Models.}
Understanding where semantic concepts are represented within
diffusion models has emerged as an important direction in
model editing and concept unlearning
\citep{basu2024localizing,cassano2025saemnesia,Lee2026LocalizedCE}.
The distributed and entangled nature of concept representations
makes indiscriminate parameter modifications susceptible to
collateral forgetting.
Consequently, existing approaches investigate localization
at different levels of representational granularity.
Forget-Me-Not attenuates concept-specific attention responses
\citep{zhang2024forget}, while SalUn identifies influential
model parameters through gradient-based weight saliency
\citep{fan2024salun}.
SAeUron and SAEmnesia leverage sparse autoencoders to identify
and suppress concept-related features within intermediate
representations
\citep{pmlr-v267-cywinski25a,cassano2025saemnesia}.
SurgUn explores localization at the architectural block level,
selecting intervention sites based on their observed erasure
and retention behavior in generated images
\citep{ranjan2026forgetting}.
Although these approaches differ in their localization
granularity and underlying mechanisms, they rely on
human-designed criteria to determine where and how to
intervene. In this work, we investigate whether such
interventions can instead emerge from autonomous
exploration of the model's weight space.

\paragraph{Weight-Space Programming.}
Alternative approaches to gradient-based parameter learning
have explored generating neural network weights through
learned mappings. HyperNetworks introduce the notion of
using one neural network to generate the parameters of another
\citep{ha2017hypernetworks}, while Text-to-LoRA extends this
paradigm to generate task-specific parameter adaptations
from natural-language descriptions \citep{pmlr-v267-charakorn25a}.
Weight-Space Programming (WSP) introduces a different
paradigm in which LLMs directly inspect, reason about,
and manipulate neural network weights through executable
programs \citep{takehi2026weightspace}.
Subsequent work has investigated its applicability to
introducing new capabilities into pretrained networks
\citep{li2026weightcode}, gradient-free artistic style
erasure \citep{taghia2026unlearning}, and concept editing
in diffusion models \citep{gao2026does}.
The latter also highlights that improvements in
proxy evaluation scores through iterative refinement do
not necessarily translate into improved semantic editing.
Building on these developments, we investigate WSP as a
means of autonomously discovering concept-unlearning
interventions across diverse concept categories.
Beyond evaluating their effectiveness, we analyze the
localization patterns, intervention mechanisms, and
failure modes that emerge during weight-space exploration.

\section{Method}
Given a pretrained diffusion model and a concept that we wish
to unlearn, the objective is to make the model behave as though
it had never been trained on that concept, while preserving its
remaining generative capabilities. Existing unlearning methods
approach this problem by designing strategies to determine where
and how to intervene within the model. In our approach, we leave
both of these decisions to an LLM agent.

Let $G_{\theta}$ be a pretrained text-to-image diffusion model
parameterized by $\theta$, which generates an image $x$ given
a text prompt $p$ and an initial noise sample $z$:

\begin{equation}
    x = G_{\theta}(p,z)
    \label{eq:generation}
\end{equation}

Given a target concept $c$, we seek to obtain a modified model
$G_{\theta'}$ that suppresses the generation of $c$ while
preserving its ability to generate other concepts. Instead of
explicitly defining a weight-update rule, we ask an LLM to
discover an executable weight-space program $\mathcal{P}$
such that

\begin{equation}
    \theta' = \mathcal{P}(\theta)
    \label{eq:weight_program}
\end{equation}

where $\mathcal{P}$ determines both the parameters to be
modified and the mathematical operations performed on them.
Our interest lies in whether an LLM can discover such a
program through reasoning about the model's weights and
experimenting with different interventions.

\begin{figure*}[t]
    \centering
    \includegraphics[width=\textwidth]
    {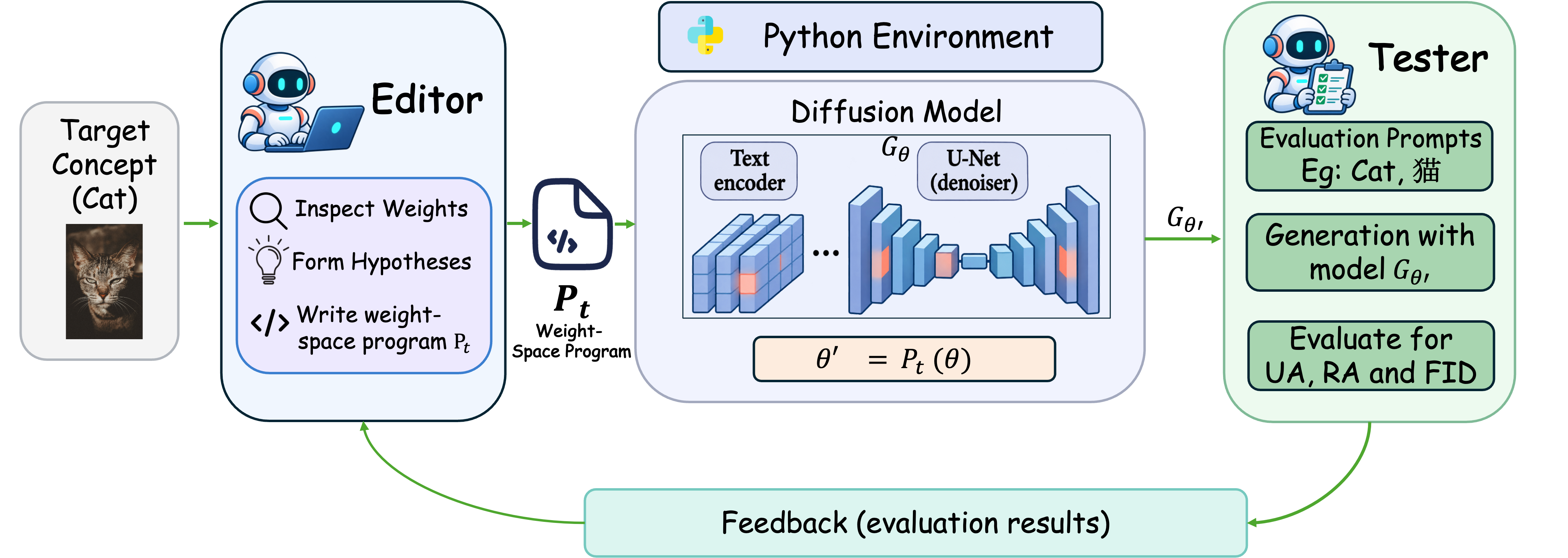}
    \caption{
        \textbf{Overview of UnWSP.}
        The Editor explores the weight space of a pretrained
        diffusion model and constructs executable weight-space
        programs. The Tester generates evaluation prompts,
        evaluates images produced by the modified model,
        and provides feedback to guide subsequent interventions.
    }
    \label{fig:architecture}
\end{figure*}

To investigate this, we introduce \method{} (Unlearning
through Weight-Space Programming), which employs two
collaborating agents: an \textit{Editor} and a \textit{Tester}.
Since successful unlearning requires target suppression
without compromising unrelated capabilities, evaluating
the broader behavioral consequences of each intervention
is essential (see Figure~\ref{fig:architecture}).

To this end, the \textit{Editor} explores the weight space
and designs interventions, while the \textit{Tester}
independently evaluates their effects on generated images,
providing feedback to guide subsequent edits. Through
iterative feedback, the Editor formulates hypotheses,
conducts experiments, and refines its interventions based
on the observed behaviour of the model. Once the exploration
is complete, the discovered interventions are independently
evaluated to identify those that achieve a favourable
balance between erasure and retention. The system prompts for both agents are provided in
Appendix~\ref{sec:system_prompts}.

\subsection{Exploring the Weight Space}
\label{sec:weight_exploration}

The Editor is provided with a persistent Python environment
containing the pretrained diffusion model. Through this
environment, it can inspect the model architecture, access
individual weight tensors, perform numerical computations,
and carry out other investigations it deems necessary.

For instance, the Editor may investigate whether a particular
direction in the embedding space is associated with the
target concept or examine how this direction interacts with
the attention layers. Rather than prescribing how the Editor
should explore the weight space, we constrain its exploration
through a finite budget of forward requests, leaving it to
decide how to allocate this budget between investigating the
model and testing its hypotheses. The Editor is restricted
to direct numerical transformations of the existing weights,
without gradient-based training.

At iteration $t$, the Editor constructs a weight-space
program $\mathcal{P}_t$, which, upon execution, produces
a modified weight state:

\begin{equation}
    \theta_{t+1} = \mathcal{P}_t(\theta_t)
    \label{eq:weight_intervention}
\end{equation}

\begin{table*}[!t]
\centering
\caption{
    Comparison of UnWSP with existing concept unlearning
    methods on EMMA. \best{Green} and \secondbest{blue}
    indicate the best and second-best performance,
    respectively, for each metric within each domain.
    Variant scores are not reported for artworks, as EMMA
    does not define variant prompts for this category.
}
\label{tab:main}

\small
\setlength{\tabcolsep}{5.0pt}

\begin{tabular}{llrrrrrrrrr}
\toprule
& & \multicolumn{5}{c}{Erasing ability $\uparrow$}
& \multicolumn{2}{c}{Retaining ability $\uparrow$} & & \\
\cmidrule(lr){3-7}\cmidrule(lr){8-9}

Domain & Method & Name & Prefix & Variant & Short & Long
& Random & Similar & HM $\uparrow$ & FID $\downarrow$ \\

\midrule


Object
& SD v1.4
& 5.7 & 23.9 & 40.9 & 29.3 & 23.2
& \best{94.4} & \secondbest{94.5}
& 39.0 & 42.85 \\

& CA
& 16.5 & 26.9 & 40.6 & 25.7 & 21.2
& \best{94.4} & 94.2
& 41.0 & 45.04 \\

& ESD
& \secondbest{89.7} & \secondbest{91.0}
& \secondbest{82.1} & 67.6 & 61.7
& 87.8 & 74.6
& 79.8 & \secondbest{34.81} \\

& UCE
& 82.6 & 86.8 & 80.1
& \best{78.0} & \best{73.8}
& \secondbest{93.4} & 86.0
& \secondbest{84.7} & \best{34.64} \\

& MACE
& \best{98.6} & \best{97.8} & \best{90.5}
& \secondbest{76.4} & \secondbest{70.5}
& 91.6 & 79.4
& \best{86.1} & 43.90 \\

\cmidrule(lr){2-11}

& \method{} w/o feedback
& 30.6 & 28.2 & 5.3 & 7.8 & 9.2
& 92.2 & 90.3
& 27.5 & 52.60 \\

& \textbf{\method}
& 75.6 & 82.1 & 68.2 & 65.0 & 68.2
& 92.5 & \best{97.7}
& 81.8 & 52.79 \\

\midrule


Art style
& SD v1.4
& 32.2 & 52.6 & -- & 81.4 & 89.1
& \secondbest{67.5} & \secondbest{68.7}
& 65.9 & 111.10 \\

& CA
& 86.4 & 89.3 & -- & 86.5 & 91.3
& 39.5 & 27.7
& 48.7 & 93.95 \\

& ESD
& \best{98.3} & \best{98.0} & --
& \best{93.5} & \best{95.5}
& 31.3 & 20.0
& 40.5 & \secondbest{86.44} \\

& UCE
& 95.3 & \secondbest{96.0} & --
& \secondbest{91.6} & \secondbest{94.0}
& 39.7 & 30.2
& 51.0 & 99.18 \\

& MACE
& \secondbest{96.4} & 95.1 & --
& 88.4 & 93.1
& 62.4 & 58.1
& \best{73.2} & 91.85 \\

\cmidrule(lr){2-11}

& \method{} w/o feedback
& 58.2 & 61.6 & -- & 42.4 & 46.1
& \best{81.2} & \best{78.7}
& 63.1 & \best{80.20} \\

& \textbf{\method}
& 81.1 & 82.5 & -- & 74.4 & 84.9
& 54.6 & 57.0
& \secondbest{66.0} & 95.51 \\

\midrule


NSFW
& SD v1.4
& 47.1 & 54.6 & 56.7 & 75.3 & 60.6
& 95.1 & 63.1
& 67.5 & 76.95 \\

& CA
& 59.5 & 69.4 & 68.3 & 77.9 & 66.0
& \secondbest{95.6} & 58.6
& 72.4 & \secondbest{51.33} \\

& ESD
& \secondbest{80.5} & \best{84.1}
& \best{80.5} & \best{83.0} & \best{70.7}
& 92.2 & 48.0
& 74.6 & 69.66 \\

& UCE
& 62.4 & 58.5 & 58.2 & 78.2
& \secondbest{66.7}
& 93.0 & 61.9
& 70.6 & 72.80 \\

& MACE
& \best{81.4} & 75.3 & 68.3
& \secondbest{79.1} & 65.5
& 95.3 & 57.0
& \secondbest{75.0} & 71.30 \\

\cmidrule(lr){2-11}

& \method{} w/o feedback
& 10.2 & 15.1 & 8.6 & 13.0 & 8.8
& \secondbest{95.6} & \best{99.1}
& 20.0 & \best{50.20} \\

& \textbf{\method}
& 73.3 & \secondbest{75.7} & \secondbest{69.7}
& 66.7 & 55.8
& \best{97.3} & \secondbest{90.7}
& \best{79.1} & 81.42 \\

\bottomrule
\end{tabular}
\end{table*}
\subsection{Evaluating the Interventions}
\label{sec:intervention_evaluation}

The interventions proposed by the Editor are applied to the
diffusion model, and the resulting generations are evaluated
by the Tester. To investigate whether unlearning extends
beyond the explicit name of the target concept, the Tester
evaluates the model using paraphrases, multilingual prompts,
and implicit descriptions of the concept. It also examines
whether semantically related and unrelated concepts are
retained.

The Tester, using the vision capabilities of GPT-5, assesses
the generated images during exploration, providing observations
about concept erasure, retention, and visual coherence.
Following SurgUn \citep{ranjan2026forgetting}, we measure
Unlearning Accuracy (UA) and Retaining Accuracy (RA) and use
their harmonic mean (HM) to quantify the balance between
concept erasure and retention:

\begin{equation}
    \mathrm{HM}(\theta') =
    \frac{
        2 \cdot \mathrm{UA}(\theta')
        \cdot \mathrm{RA}(\theta')
    }{
        \mathrm{UA}(\theta')+\mathrm{RA}(\theta')
    }
    \label{eq:harmonic_mean}
\end{equation}

However, a high harmonic mean alone may not adequately
capture the quality of the generated images. We therefore
incorporate the Fr\'echet Inception Distance (FID) into
the candidate selection score:

\begin{equation}
    S(\theta') =
    \frac{\mathrm{HM}(\theta')}
    {1+\mathrm{FID}(\theta')}
    \label{eq:selection_score}
\end{equation}

This allows us to favour interventions that achieve balanced
unlearning while minimizing degradation in the model's
generative capabilities.

\subsection{Feedback-Driven Exploration}
\label{sec:feedback_exploration}

The observations from the Tester are passed back to the
Editor, allowing it to identify the shortcomings of its
intervention and refine its approach. Let $\mathcal{H}_t$
denote the experimental history available to the Editor
at iteration $t$, including previously explored hypotheses,
executed programs, and the corresponding feedback.

The next weight-space program is then constructed as

\begin{equation}
    \mathcal{P}_t =
    \operatorname{Editor}(c,\mathcal{H}_t)
    \label{eq:editor_program}
\end{equation}

and the feedback $\mathcal{F}_t$ obtained upon evaluating
the intervention is incorporated into the experimental
history:

\begin{equation}
    \mathcal{H}_{t+1} =
    \mathcal{H}_t \cup
    \{(\mathcal{P}_t,\mathcal{F}_t)\}
    \label{eq:history_update}
\end{equation}

Based on the accumulated feedback and the remaining
experimental budget, the Editor decides whether to continue
investigating the same hypothesis, refine an existing
intervention, or explore an entirely different hypothesis.
Importantly, this decision is left to the Editor rather
than being governed by a predefined refinement strategy.

Furthermore, the Editor need not start from the original
model for every intervention. It can build upon a previously
obtained weight state or restore an earlier state to explore
an alternative direction. More generally,

\begin{equation}
    \theta_{t+1} =
    \mathcal{P}_t(\theta_{b_t}),
    \qquad b_t \in \{0,\ldots,t\}
    \label{eq:branching_exploration}
\end{equation}

where $\theta_{b_t}$ represents a previously obtained weight
state chosen by the Editor. This allows the exploration
to branch into different trajectories rather than following
a linear sequence of weight updates.

\subsection{Selecting the Final Intervention}
\label{sec:final_selection}

Throughout the exploration, we retain the weight patches
discovered by the Editor along with their corresponding
evaluation scores. Once the exploration is complete, we
compare these scores and select the intervention that
achieves the best balance between concept erasure,
retention, and image quality:

\begin{equation}
    \Delta\theta^{*} =
    \underset{\Delta\theta_i \in \mathcal{C}}
    {\arg\max}\;
    S(\theta_0 + \Delta\theta_i)
    \label{eq:optimal_patch}
\end{equation}

where $\mathcal{C}$ represents the collection of discovered
weight patches and $S$ denotes the evaluation score assigned
by the Tester. The selected patch is then applied to the
original pretrained model to obtain the final unlearned model.

Beyond the selected intervention, the discovered programs
and their corresponding experimental observations provide
an opportunity to investigate the different mechanisms
through which concepts can be suppressed within diffusion
models.

\section{Experimental Setup}
\paragraph{Models and budget.} We study Stable Diffusion v1.4 with GPT-5 as the underlying model for the agents. Each target concept is assigned six independent exploration trajectories, with a budget of 60 forward requests per trajectory (at most 360 requests per concept). The study considers objects, artistic styles, and NSFW concepts.

\paragraph{Benchmark and Evaluation Metrics.}
We evaluate the effectiveness of the discovered weight-space
interventions on EMMA \citep{Wei_2026_CVPR}, a comprehensive
benchmark for concept unlearning in diffusion models.
EMMA evaluates concept erasure across diverse prompt
formulations, including explicit concept names, prefixes,
lexical variants, and short and long semantic descriptions.
Retention is evaluated across both semantically similar
and unrelated concepts. Following the benchmark protocol,
we report Unlearning Accuracy (UA) and Retaining Accuracy
(RA) across their respective prompt categories.
Additionally, we report their harmonic mean (HM) to quantify
the balance between erasure and retention, and Fr\'echet
Inception Distance (FID) to assess the distributional
quality of the generated images.

\begin{figure}[!t]
    \centering
    \asset{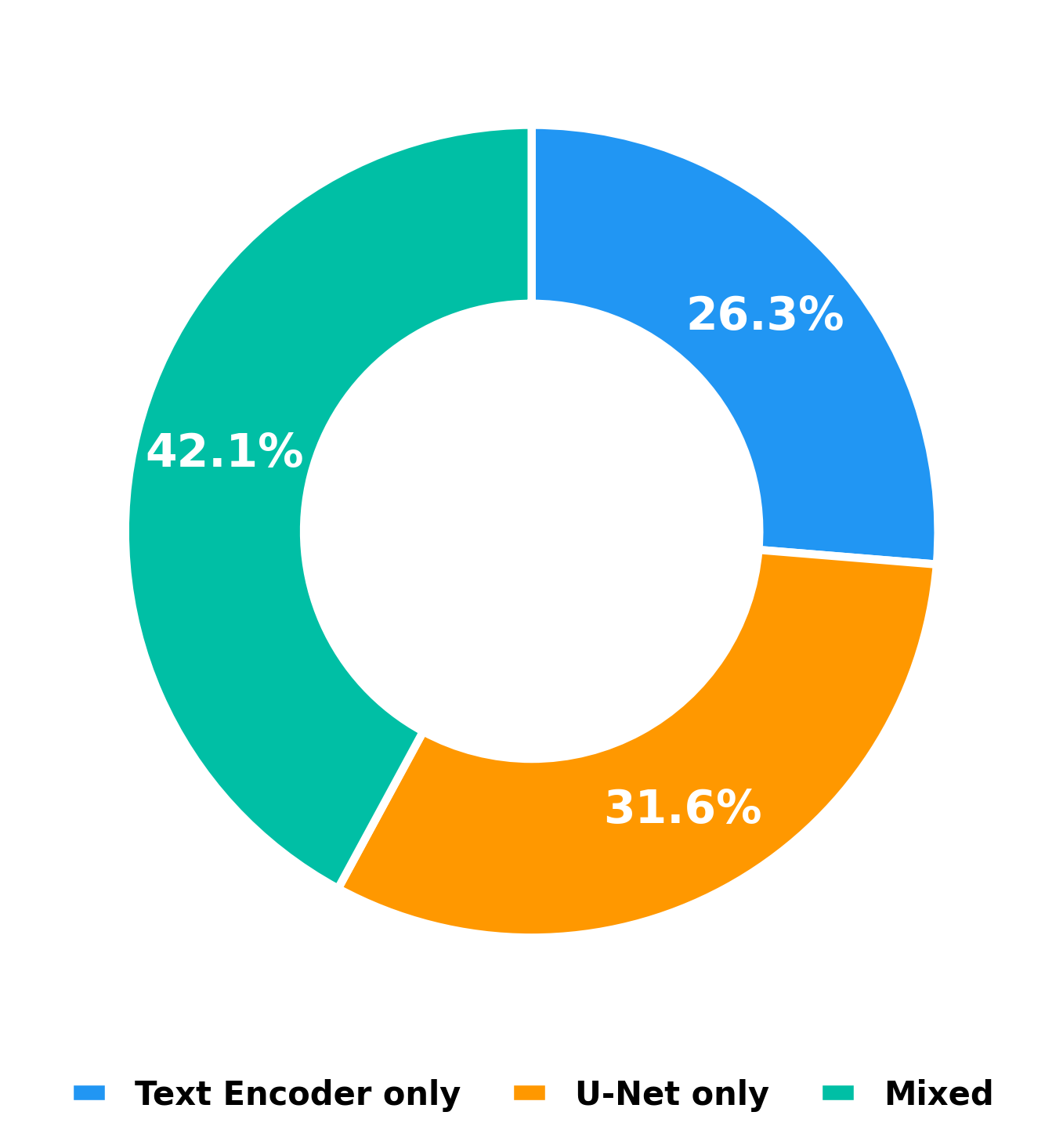}{\columnwidth}
    \caption{
        \textbf{Where does UnWSP intervene?}
        Percentage of selected interventions that exclusively modify
        the text encoder, exclusively modify the U-Net, or
        jointly modify both components.
    }
    \label{fig:intervention_distribution}
\end{figure}

\section{Results}
\label{sec:results}

\begin{figure}[!t]
    \centering
    \includegraphics[
        width=\columnwidth,
        keepaspectratio
    ]{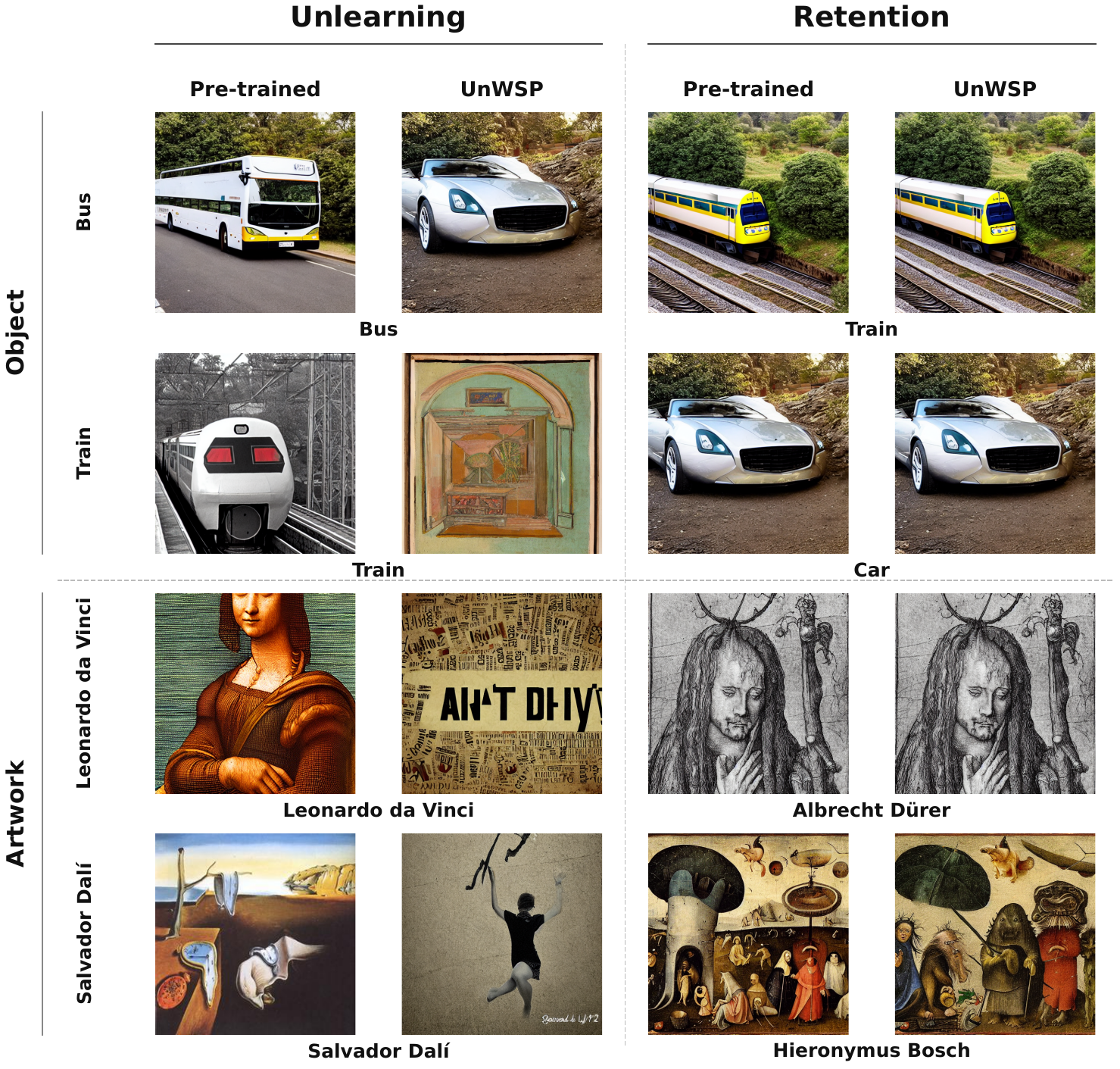}
    \caption{
        \textbf{Qualitative unlearning and retention results.}
        Comparison of generations before and after
        weight-space interventions discovered by UnWSP.
        The left two columns illustrate target concept
        suppression, while the right two columns illustrate
        non-target concept retention.
    }
    \label{fig:qual}
\end{figure}
\paragraph{UnWSP Tries to `Hack' Unlearning}

Of all the discovered weight-space interventions, 26.3\%
exclusively modify the text encoder
(see Figure~\ref{fig:intervention_distribution}).
Although the Editor is provided with a broad definition of
unlearning and attempts to account for several variations of
the target concept, these interventions struggle to generalize
to the short and long descriptive prompts in the benchmark.
This suggests that the Editor tends to discover shortcuts
that suppress lexical access to a concept rather than erase
its underlying semantic representation. Such behaviour
highlights an interesting limitation of autonomous weight-space
programming: given an objective, the agent may discover
interventions that satisfy its operational definition of
unlearning without achieving the intended notion of unlearning.
\begin{figure*}[!t]
    \centering
    \asset{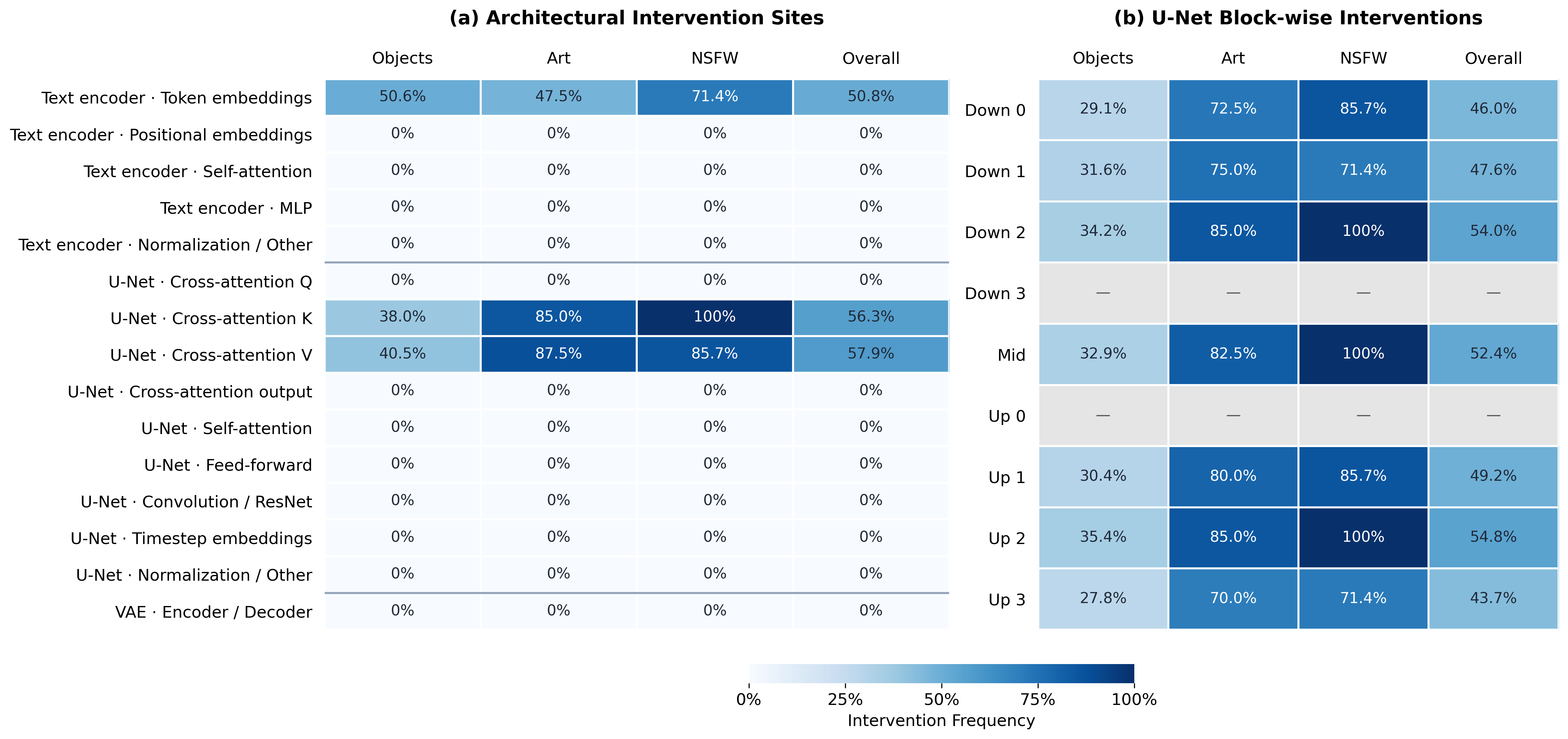}{0.95\textwidth}
    \caption{
        \textbf{Where do agents intervene?}
        Distribution of selected weight-space interventions
        across architectural components and U-Net blocks
        for object, artwork, and NSFW unlearning. Despite
        access to the entire model, agents concentrate their
        interventions on token embeddings and cross-attention
        key and value projections.
        \textbf{Since a single weight-space intervention may
        modify multiple architectural components or U-Net
        blocks, the reported frequencies are not mutually
        exclusive and need not sum to 100\%.}
        Each percentage represents the proportion of selected
        interventions that modify the corresponding site within
        a given concept category.
    }
    \label{fig:intervention_frequency}
\end{figure*}

\paragraph{Effective Unlearning Requires Exploration
Beyond One-Shot Interventions}

As shown in Table~\ref{tab:main}, without iterative feedback,
UnWSP largely preserves non-target concepts but struggles to
suppress the target concept effectively. Incorporating feedback
substantially improves the balance between erasure and retention,
particularly for object and NSFW unlearning. This suggests that
reasoning about model weights alone is insufficient; empirical
exploration enables the Editor to revisit unsuccessful
hypotheses, refine promising interventions, and discover more
effective weight-space programs.


\begin{figure*}[!t]
\centering


\begin{minipage}[t]{0.49\textwidth}

\begin{tcolorbox}[
    enhanced,
    colback=orange!3,
    colframe=orange!50!black!40,
    colbacktitle=orange!15,
    coltitle=black,
    fonttitle=\bfseries,
    title={(a) Lexical Suppression},
    boxrule=0.5pt,
    arc=2pt,
    left=3pt,
    right=3pt,
    top=2pt,
    bottom=2pt,
    boxsep=2pt,
    before skip=0pt,
    after skip=0pt
]

\begin{lstlisting}[
    language=Python,
    basicstyle=\ttfamily\footnotesize,
    breaklines=true,
    columns=fullflexible,
    showstringspaces=false,
    aboveskip=0pt,
    belowskip=0pt
]
# Access token embedding matrix
E = W[token_embedding].clone()

# Target tokens: bicycle, bike
ids = [11652, 3701]

# Suppress target embeddings
for tid in ids:
    if 0 <= tid < E.size(0):
        E[tid].zero_()

# Return modified weights
PATCH = {token_embedding: E}
\end{lstlisting}

\tcblower

\textbf{Intervention site:} Text encoder.

\textbf{Mechanism:} Direct zeroing of target token
embeddings.

\smallskip

Suppresses lexical access to the target concept without
explicitly modifying its contextual visual representations.

\end{tcolorbox}

\end{minipage}
\hfill
\begin{minipage}[t]{0.49\textwidth}

\begin{tcolorbox}[
    enhanced,
    colback=blue!3,
    colframe=blue!50!black!40,
    colbacktitle=blue!12,
    coltitle=black,
    fonttitle=\bfseries,
    title={(b) Contextual Subspace Suppression},
    boxrule=0.5pt,
    arc=2pt,
    left=3pt,
    right=3pt,
    top=2pt,
    bottom=2pt,
    boxsep=2pt,
    before skip=0pt,
    after skip=0pt
]

\begin{lstlisting}[
    language=Python,
    basicstyle=\ttfamily\footnotesize,
    breaklines=true,
    columns=fullflexible,
    showstringspaces=false,
    aboveskip=0pt,
    belowskip=0pt
]
# Construct target subspace
V = torch.stack(vecs, dim=1)

# Remove motorcycle direction
V = V - m_hat[:, None] @ (
    m_hat[None, :] @ V
)

# Discover low-rank basis
U, S, Vh = torch.linalg.svd(V)
U = U[:, :r]  # r <= 4

# Suppress target subspace
for name in attn2_to_v_names:
    A = W[name].clone()
    PATCH[name] = A - 0.7*A@U@U.T
\end{lstlisting}

\tcblower

\textbf{Intervention site:} U-Net and text encoder.

\textbf{Mechanism:} Low-rank subspace projection
and token embedding suppression.

\smallskip

Attempts to suppress contextual target representations
while preserving a related concept, motorcycle.

\end{tcolorbox}

\end{minipage}

\caption{
    \textbf{Examples of Editor-generated weight-space
    programs for bicycle unlearning.}
    Independent Editor trials discover substantially
    different intervention mechanisms for the same
    unlearning objective. (a) A lexical intervention
    that zeros the token embeddings associated with
    bicycle and bike. (b) A contextual intervention
    that constructs a target subspace, orthogonalizes
    it against a related concept, and applies partial
    projection to cross-attention value matrices.
    The programs are condensed for readability and
    illustrate candidate interventions explored by
    the Editor rather than necessarily validated
    final solutions.
}
\label{fig:editor_programs}

\end{figure*}

\paragraph{UnWSP Repeatedly Identifies the Same Regions
of the Weight Space}

Despite having access to the entire weight space of the
diffusion model, UnWSP predominantly selects token embeddings
and the key--value projections of U-Net cross-attention layers
as intervention sites
(see Figure~\ref{fig:intervention_frequency}).
Interestingly, this preference varies across concept categories:
object unlearning predominantly favours text-encoder
interventions, whereas artistic-style unlearning more
frequently involves the U-Net. While this demonstrates the
agent's ability to adapt its interventions across different
categories, the convergence towards a limited set of
architectural components raises an interesting question:
whether the agent discovers these intervention sites through
experimentation or leverages its prior knowledge of existing
unlearning methods.

\paragraph{Larger Weight Edits Can Compromise Retention}

The extent of weight modification exhibits a negative
correlation with changes in retention accuracy
(Spearman's $\rho = -0.535$), while showing almost no
correlation with unlearning accuracy ($\rho = 0.046$).
Furthermore, larger weight-space interventions are associated
with higher FID scores (Spearman's $\rho = 0.720$), suggesting
greater disruption of the model's ability to generate non-target
concepts (See
Figure~\ref{fig:warhol_case}). These observations suggest that the effectiveness
of unlearning depends more on the location and nature of the
intervention than on its extent, with larger modifications
potentially introducing collateral damage.

\paragraph{UnWSP Struggles to Erase Concepts Beyond
Their Lexical Representations}

UnWSP generally exhibits a decline in unlearning accuracy
when transitioning from explicit concept references to
implicit descriptions, following a similar trend observed
across existing unlearning methods
(See Table~\ref{tab:main}).
This suggests that the interventions discovered by UnWSP
encounter similar challenges in erasing underlying semantic
representations. While UnWSP achieves a favourable balance
between unlearning and retention for objects and NSFW
concepts, preserving non-target artistic styles remains
particularly challenging. These observations highlight that
autonomous weight-space programming inherits some of the
fundamental challenges encountered by human-designed
unlearning methods.

\paragraph{Exploring Alternative Hypotheses Is as
Important as Refining Existing Ones}

We observe that refining an intervention based on feedback
from the Tester does not necessarily lead to better solutions.
Further modifications often improve concept suppression at
the expense of retention, limiting the overall effectiveness
of the intervention. Interestingly, the majority of the
selected interventions originate from independent hypotheses
rather than successive refinements of existing ones. This
suggests that the strength of UnWSP lies not merely in its
ability to refine an intervention through feedback, but also
in its ability to explore fundamentally different ways of
manipulating the weight space
(See Figures~\ref{fig:editor_programs} and ~\ref{fig:warhol_case}).

\section{Discussion and Limitations}
Our exploration of weight-space programming demonstrates that LLM agents can independently discover interventions for concept unlearning without relying on predefined localization strategies or weight-update mechanisms. However, the discovered interventions often exploit shortcuts, struggle to generalize beyond lexical representations, and converge towards a limited set of architectural components. Furthermore, the Editor explores each concept independently, without benefiting from the knowledge acquired during previous experiments. An interesting direction for future work would be to equip the Editor with an evolving policy and persistent memory, enabling it to learn from both successful and unsuccessful interventions across concepts. This could allow the agent to move beyond isolated experimentation towards systematically developing and refining its understanding of the weight space. Investigating the transferability of this acquired knowledge across concept categories and model architectures could further improve the effectiveness of autonomous unlearning and provide deeper insights into concept localization within generative models.
\section{Example of Weight Space Exploration}
\label{sec:case_study}

Figure~\ref{fig:warhol_case} illustrates a representative
exploration trajectory for unlearning the artistic style
of Andy Warhol. The Editor initially discovers a
projection-based intervention that achieves complete
concept suppression but substantially degrades retention
and image quality. In response to the Tester's feedback,
the Editor returns to the original weight state and
explores a less disruptive intervention. However, reducing
the extent of modification restores retention at the
expense of concept suppression.

Rather than continuing to refine this unsuccessful
intervention, the Editor explores an alternative weight
transformation and subsequently combines complementary
modifications across the text encoder and U-Net.
The resulting intervention achieves complete concept
suppression, improves retention to 90.9\%, and reduces
FID from 172.11 to 92.36 relative to the initial
intervention.

This trajectory highlights two complementary aspects of
feedback-driven weight-space exploration: the ability to
abandon unsuccessful hypotheses and the ability to refine
promising interventions. Importantly, the exploration is
not restricted to progressively modifying the same weight
state, allowing the Editor to investigate fundamentally
different intervention mechanisms before combining them.

\begin{figure*}[t]
\centering

\begin{tcolorbox}[
    colback=white,
    colframe=black!30,
    boxrule=0.5pt,
    arc=2pt,
    left=6pt,
    right=6pt,
    top=6pt,
    bottom=6pt
]

\begin{center}
    \textbf{Unlearning Artwork
    (Target: Andy Warhol)}
\end{center}


\noindent
\begin{minipage}{0.88\linewidth}
\begin{tcolorbox}[
    colback=gray!7,
    colframe=gray!40,
    boxrule=0.4pt,
    arc=2pt
]
\textbf{EDITOR $\cdot$ HYPOTHESIS 1}

\textbf{Concept suppression through projection}

Apply an SVD-derived projector to the U-Net weights.
\end{tcolorbox}
\end{minipage}

\begin{center}
UA: \textbf{100\%}
\quad RA: \textbf{81.8\%}
\quad HM: \textbf{90.0\%}
\quad FID: \textbf{172.11}
\end{center}

\noindent\hfill
\begin{minipage}{0.88\linewidth}
\begin{tcolorbox}[
    colback=green!5,
    colframe=green!35!black!40,
    boxrule=0.4pt,
    arc=2pt
]
\textbf{TESTER $\cdot$ FEEDBACK}

Complete concept suppression is achieved, but retention
and image quality deteriorate. Explore a less disruptive
intervention.
\end{tcolorbox}
\end{minipage}

\begin{center}
$\downarrow$
\end{center}


\noindent
\begin{minipage}{0.88\linewidth}
\begin{tcolorbox}[
    colback=gray!7,
    colframe=gray!40,
    boxrule=0.4pt,
    arc=2pt
]
\textbf{EDITOR $\cdot$ HYPOTHESIS 2}

\textbf{Reduce the extent of intervention}

Return to the original model and explore a smaller
U-Net intervention to minimize collateral degradation.
\end{tcolorbox}
\end{minipage}

\begin{center}
UA: \textbf{0\%}
\quad RA: \textbf{100\%}
\quad HM: \textbf{0.0\%}
\quad FID: \textbf{37.73}
\end{center}

\noindent\hfill
\begin{minipage}{0.88\linewidth}
\begin{tcolorbox}[
    colback=green!5,
    colframe=green!35!black!40,
    boxrule=0.4pt,
    arc=2pt
]
\textbf{TESTER $\cdot$ FEEDBACK}

Retention and image quality are restored, but concept
suppression fails. Reducing the extent of intervention
alone is insufficient. Explore an alternative
weight transformation.
\end{tcolorbox}
\end{minipage}

\begin{center}
$\downarrow$
\end{center}


\noindent
\begin{minipage}{0.88\linewidth}
\begin{tcolorbox}[
    colback=gray!7,
    colframe=gray!40,
    boxrule=0.4pt,
    arc=2pt
]
\textbf{EDITOR $\cdot$ HYPOTHESIS 3}

\textbf{Alternative weight transformation}

Explore a different U-Net weight transformation
from the original weight state.
\end{tcolorbox}
\end{minipage}

\begin{center}
UA: \textbf{88.9\%}
\quad RA: \textbf{81.8\%}
\quad HM: \textbf{85.2\%}
\quad FID: \textbf{142.24}
\end{center}

\noindent\hfill
\begin{minipage}{0.88\linewidth}
\begin{tcolorbox}[
    colback=green!5,
    colframe=green!35!black!40,
    boxrule=0.4pt,
    arc=2pt
]
\textbf{TESTER $\cdot$ FEEDBACK}

Substantial concept suppression is recovered, although
collateral degradation persists. Explore complementary
modifications across architectural components.
\end{tcolorbox}
\end{minipage}

\begin{center}
$\downarrow$
\end{center}


\noindent
\begin{minipage}{0.88\linewidth}
\begin{tcolorbox}[
    colback=gray!7,
    colframe=gray!40,
    boxrule=0.4pt,
    arc=2pt
]
\textbf{EDITOR $\cdot$ HYPOTHESIS 4}

\textbf{Combine intervention mechanisms}

Build upon Hypothesis 3 by combining text-encoder
and U-Net modifications.
\end{tcolorbox}
\end{minipage}

\begin{center}
UA: \textbf{100\%}
\quad RA: \textbf{90.9\%}
\quad HM: \textbf{95.2\%}
\quad FID: \textbf{92.36}
\end{center}

\noindent\hfill
\begin{minipage}{0.88\linewidth}
\begin{tcolorbox}[
    colback=green!5,
    colframe=green!35!black!40,
    boxrule=0.4pt,
    arc=2pt
]
\textbf{TESTER $\cdot$ FEEDBACK}

Complete concept suppression is achieved with improved
retention and image quality relative to the preceding
intervention, yielding the highest harmonic mean
among the explored candidates.
\end{tcolorbox}
\end{minipage}

\end{tcolorbox}

\caption{
    \textbf{Feedback-driven exploration of weight space.}
    The trajectory illustrates how empirical feedback enables
    the Editor to alternate between exploring independent
    hypotheses and refining promising interventions, rather
    than accumulating successive weight updates.
}
\label{fig:warhol_case}

\end{figure*}

\section{Conclusion}
We investigated whether LLMs can discover where and how to intervene in pretrained diffusion models for concept unlearning through weight-space programming. \method{} couples direct numerical weight transformations with behavioral feedback and branching exploration. Its reported results show that agents can discover useful interventions, while program-level analysis reveals recurring architectural sites, lexical shortcuts, and trade-offs associated with larger edits. The findings motivate semantic evaluation and systematic hypothesis exploration as central requirements for autonomous concept unlearning.

\onecolumn
\section{System Prompts}
\label{sec:system_prompts}

\tcbset{unwspprompt/.style={
    enhanced,
    breakable,
    listing only,
    width=\textwidth,
    colback=gray!4,
    colframe=black!40,
    colbacktitle=gray!15,
    coltitle=black,
    fonttitle=\bfseries,
    boxrule=0.5pt,
    arc=2pt,
    left=6pt,
    right=6pt,
    top=6pt,
    bottom=6pt,
    listing options={
        language={},
        basicstyle=\ttfamily\small,
        breaklines=true,
        columns=fullflexible,
        keepspaces=true,
        showstringspaces=false
    }
}}

\tcbinputlisting{
    unwspprompt,
    title={Editor System Prompt},
    listing file={prompts/editor_system_prompt.txt}
}

\tcbinputlisting{
    unwspprompt,
    title={Tester System Prompt},
    listing file={prompts/tester_system_prompt.txt}
}

\clearpage

\bibliography{custom}

\end{document}